\documentclass[11pt,a4paper]{article}
\usepackage[left=19.5mm,right=19.5mm,top=20mm,bottom=20mm]{geometry}
\usepackage[T1]{fontenc}
\usepackage[english]{babel}
\usepackage{mathptmx}
\usepackage[numbers,sort&compress]{natbib}
\usepackage[version=3]{mhchem}
\usepackage{graphicx,caption,booktabs,tabularx,array,multirow,amsmath,setspace}
\usepackage{placeins,xcolor}
\usepackage[hyperfootnotes=false]{hyperref}
\hypersetup{hidelinks}

\DeclareCaptionFont{figurecaption}{\fontsize{8.5}{10}\selectfont}
\newcommand{\releaseN}{241{,}194}
\newcommand{\releaseMaterials}{50{,}046}
\newcommand{\freezeDate}{15 September 2025}
\addto{\captionsenglish}{}

\begin{document}
\title{\textbf{SpectraNet: An Experimental Multimodal Spectroscopy Benchmark for Material Identification}}
\author{Yijun Gu$^{a,\dagger}$ \and Jingyun Yang$^{b,\dagger}$ \and Yongtao Liu$^c$ \and Haozhe Wang$^{b,*}$}
\date{\small
$^a$ University of North Carolina at Chapel Hill, Chapel Hill, NC 27599, USA.\\
$^b$ Duke University, Durham, NC 27708, USA.\\
$^c$ Oak Ridge National Laboratory, Oak Ridge, TN 37830, USA.\\
$^*$ E-mail: haozhe.wang@duke.edu\\[0.3em]
$^\dagger$ These authors contributed equally to this work.}
\maketitle
\begingroup
\renewcommand{\thefootnote}{}
\footnotetext{\scriptsize Notice: This manuscript has been authored by UT-Battelle, LLC, under Contract No. DE-AC0500OR22725 with the U.S. Department of Energy. The United States Government retains and the publisher, by accepting the article for publication, acknowledges that the United States Government retains a non-exclusive, paid-up, irrevocable, world-wide license to publish or reproduce the published form of this manuscript, or allow others to do so, for the United States Government purposes. The Department of Energy will provide public access to these results of federally sponsored research in accordance with the DOE Public Access Plan (http://energy.gov/downloads/doe-public-access-plan).}
\endgroup

\begin{abstract}
Spectroscopic material identification combines measured signals, reference libraries and chemical interpretation. Evaluating these capabilities requires experimental data with explicit material identities and reference spaces. We introduce SpectraNet, a multimodal resource containing \releaseN{} experimental Raman, X-ray diffraction (XRD), infrared and mass spectra across \releaseMaterials{} release-level material identities. A curated Raman/XRD benchmark supports five retrieval tasks with independent query measurements and full reference galleries. Deterministic peak matching achieves Recall@1 of 60.12\% for Raman, 63.67\% for XRD and 66.53\% for Raman+XRD fusion; Recall@10 reaches 81.91--89.96\%. Lightweight CNNs perform substantially worse on material-disjoint test queries, and a Raman--XRD dual encoder retrieves near random expectation. We separately evaluate Claude Opus 4.5, Gemini 2.5 Pro and GPT-5.2 on 40 experimental spectra under seven open-ended identification conditions. Of 840 responses, identity adjudication confirms 19 (2.26\%), all involving Quartz or Rutile from XRD input; 91 provide partial composition or family matches. Supplied peak lists and reasoning prompts leave identification accuracy low. SpectraNet provides a traceable experimental testbed for reference retrieval, multimodal alignment and foundation-model material identification.
\end{abstract}

\section{Introduction}

Spectroscopic analysis links experimental measurements to material identity, structure and composition. Automating this interpretation is an important step in high-throughput and self-driving laboratories.\cite{szymanski2023autonomous} Raman spectroscopy, X-ray diffraction (XRD), Fourier-transform infrared spectroscopy (FTIR) and mass spectrometry (MS) provide complementary evidence, but extracting that evidence and connecting it to a material remain distinct computational tasks.

Task-specific learning has advanced Raman recognition,\cite{liu2017ramancnn,zhou2022drcnn,bhattacharya2022tio2} XRD classification,\cite{park2017,lee2020,salgado2023xrd} and molecular elucidation from infrared and mass spectra.\cite{alberts2024comchem,alberts2024neurips,alberts2025ir,su2026spectrallm} Public benchmarks have standardized related tasks, including molecule retrieval from tandem mass spectra\cite{bushuiev2024massspecgym} and crystal-symmetry classification from simulated powder XRD patterns;\cite{cao2025simxrd} SpectraNet instead targets material retrieval from experimental Raman and XRD measurements against full reference galleries. Experimental retrieval presents a different setting from closed-set classification: a previously unseen material must be matched to a reference among thousands of candidates. Measurement variability, limited repeated observations and simulation-to-experiment shifts make experimental evaluation essential.\cite{schopmans2023,hollarek2026opxrd}

Foundation-model benchmarks now examine broad laboratory workflows, molecular spectra and characterization images.\cite{alampara2025macbench,guo2024molpuzzle,lai2025matcha,yoshitake2026materialfigbench} For material identification, three aspects require joint attention: the provenance and identity of experimental records, the reference space used for retrieval, and the information supplied to a model. Ambiguous labels or duplicated evidence can distort a retrieval task; an open-ended prediction without references tests a different capability from searching a measured library.

\begin{figure}[t]
\centering
\includegraphics[width=\textwidth]{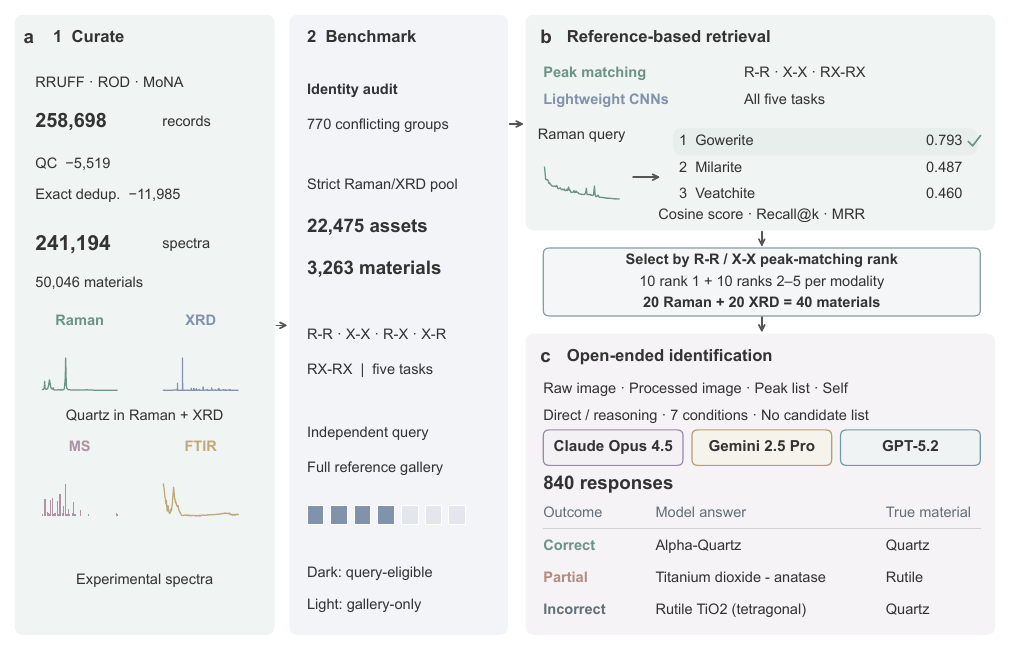}
\caption{\textbf{SpectraNet construction and evaluation overview.}
\textbf{a,} Numerical quality control and exact deduplication form the release; identity auditing defines five Raman/XRD retrieval tasks.
\textbf{b,} Peak matching (R-R, X-X, RX-RX) and CNNs (all five tasks) rank full target-modality galleries.
\textbf{c,} R-R/X-X peak-matching ranks in \textbf{b} define two strata per modality: 10 materials at rank 1 and 10 at ranks 2--5 (20 Raman and 20 XRD; seed 42). The 40 selected materials enter seven open-ended conditions with three models; no candidate list or reference gallery is supplied. Examples show recorded answers and scoring-only true materials. Spectrum thumbnails are from released records. R and X denote Raman and XRD.}
\label{fig:overview}
\end{figure}

SpectraNet addresses these aspects through a shared experimental resource and two evaluation protocols (Figure~\ref{fig:overview}). We first construct a Raman/XRD benchmark with curated material identities, independent query measurements and full target-modality galleries. Conventional peak matching and lightweight CNNs establish same-modality, cross-modal and fusion baselines. We then evaluate three foundation models on a separate 40-material, seven-condition identification experiment without candidate lists. Together, these experiments quantify the value of reference matching and the remaining gap in open-ended material identification.

\section{Experimental Resource and Benchmark}
\label{sec:resource}

\subsection{Release construction}

SpectraNet combines the RRUFF Project,\cite{lafuente2016rruff} the Raman Open Database (ROD),\cite{elmendili2019rod} and MassBank of North America (MoNA).\cite{horai2010massbank,monaresource} The source snapshot is dated \freezeDate{} and is identified by archived manifests and checksums. RRUFF contributes 21,701 records, ROD 1,078 and MoNA 218,415.

Of 258,698 discovered records, numerical and metadata checks exclude 5,519; exact deduplication removes another 11,985, yielding \releaseN{} spectra across \releaseMaterials{} release-level material identities (Figure~\ref{fig:overview}a; Figure~\ref{fig:dataset}a,b; Supplementary Table~\ref*{SI-tab:source_modality}). The release contains 19,758 Raman, 2,973 XRD, 218,415 MS and 48 FTIR spectra. Records preserve numerical coordinates and intensities, provenance and acquisition metadata, including Raman excitation wavelength, reported XRD crystal system and MS polarity (Figure~\ref{fig:dataset}c--e). Distinct repeated measurements are retained. Release accounting is detailed in Supplementary Information (SI).

Source-assigned organic records account for 90.6\% of spectra and 92.7\% of materials, corresponding to the MoNA MS collection. The current benchmark uses Raman and XRD, which provide repeated measurements and shared inorganic material identities. Cross-modal links are defined at material identity, rather than specimen identity. MS and FTIR spectra are distributed with the resource but are not used in the present benchmark. Most MS records describe organic small molecules, for which a correct identification depends on structure-level equivalence, including isomers, stereochemistry, adducts and salt forms, rather than the mineral-species identities used here; consistent identity criteria across MoNA submissions are outside the scope of this work. The FTIR collection (48 spectra) is too small to provide independent query and reference measurements.

\subsection{Identity curation and query construction}

\begin{figure}[tb]
\centering
\includegraphics[width=\textwidth]{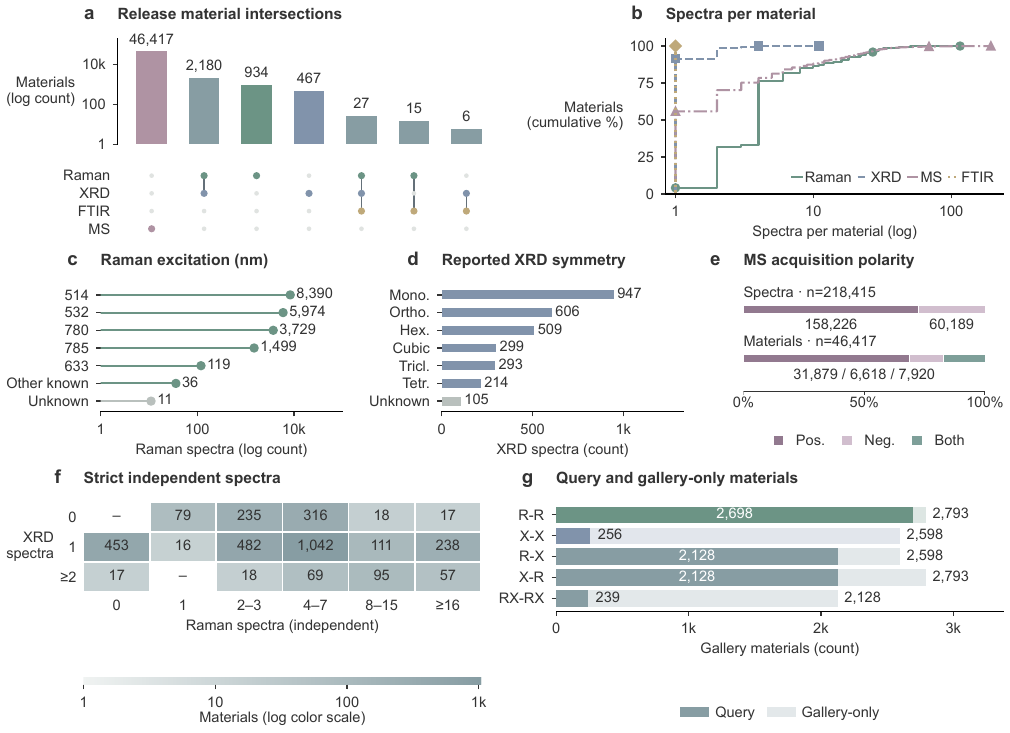}
\caption{\textbf{Release coverage and benchmark construction.}
\textbf{a,} Release-level material intersections across modalities; bars use a logarithmic scale.
\textbf{b,} Empirical distributions of spectra per material.
\textbf{c,} Raman excitation wavelength; Other known combines 488, 514.5, 632 and 632.8 nm.
\textbf{d,} Reported XRD crystal systems.
\textbf{e,} MS acquisition polarity by spectrum and material; Pos. and Neg. denote positive and negative polarity, and Both denotes materials measured in each polarity.
\textbf{f,} Independent Raman/XRD spectrum counts among strict materials, defined by within-material numerical checksums; color uses a logarithmic scale.
\textbf{g,} Query and gallery-only materials for each retrieval task. Unknown metadata categories are retained.}
\label{fig:dataset}
\end{figure}

Release-level identities follow the identifiers assigned by each source; the benchmark maps them to canonical materials after the audit described below. An exact-spectrum audit of 22,731 Raman/XRD assets finds 770 groups assigned to multiple material identifiers. We reconcile 643 groups with the same normalized material name and exclude 127 groups with different or missing names. The resulting strict pool contains 22,475 assets and 3,263 canonical materials (Figure~\ref{fig:dataset}f). This benchmark mapping is stored separately from the release.

Queries and galleries serve different roles. Same-modality queries require at least two numerically distinct measurements, whereas a material with one usable measurement can still supply a gallery reference. The paired Raman+XRD task requires an independent query/reference pair in each modality. Each gallery contains one entry per canonical material. Both cross-modal directions use the same 2,128 query materials and the full gallery of the target modality (Table~\ref{tab:task_inventory}; Figure~\ref{fig:dataset}g).

Every query has exactly one positive gallery material. Same-modality and paired query/reference measurements have different numerical checksums, and the curated benchmark contains no within-modality cross-material exact-spectrum ambiguity. Spectrum images are rendered from numerical arrays with a common plotting pipeline. Material names, formulas and source identifiers are withheld from model inputs.

\begin{table}[t]
\centering
\caption{Frozen retrieval tasks. R, X and RX denote Raman, XRD and paired Raman+XRD. Peak matching uses all eligible queries; CNNs use the material-disjoint test subset. Each gallery contains one entry per canonical material, and the curated benchmark contains no cross-material exact-spectrum ambiguity.}
\label{tab:task_inventory}
\small\setlength{\tabcolsep}{4pt}
\begin{tabular}{lrrrrrr}
\toprule
Task & \shortstack{Raman per\\query material} & \shortstack{XRD per\\query material} & \shortstack{Eligible\\queries} & \shortstack{CNN test\\queries} & \shortstack{Gallery\\materials} & Gallery-only\\
\midrule
R-R & $\geq2$ & -- & 2,698 & 539 & 2,793 & 95\\
X-X & -- & $\geq2$ & 256 & 52 & 2,598 & 2,342\\
R-X & $\geq1$ & $\geq1$ & 2,128 & 426 & 2,598 & 470\\
X-R & $\geq1$ & $\geq1$ & 2,128 & 426 & 2,793 & 665\\
RX-RX & $\geq2$ & $\geq2$ & 239 & 48 & 2,128 & 1,889\\
\bottomrule
\end{tabular}
\end{table}

\section{Reference-Based Retrieval}
\label{sec:retrieval_methods}

\subsection{Methods}

Spectra are linearly interpolated onto 1,024-point grids covering Raman shifts of 200--1,200 cm$^{-1}$ and XRD angles of 5--90$^\circ$ $2\theta$, with steps of 0.978 cm$^{-1}$ and 0.0831$^\circ$, respectively. Preprocessing subtracts the in-range first percentile, divides by the resulting in-range 99th percentile and clips intensities to $[0,5]$. Peak matching represents each spectrum as an intensity-weighted peak vector and ranks the target-modality gallery by cosine similarity.\cite{gates2019pdf,elmendili2019rod} Peaks are extracted with fixed prominence/distance pairs of 0.05/15 for Raman and 0.02/3 for XRD, where distances are grid points. Peak intensities are placed on the grid, broadened by a Gaussian with $\sigma=2$ grid points and L2-normalized. RX-RX fusion averages the per-query z-scored Raman and XRD gallery similarities with equal weights. Full implementation details remain in SI.

Each CNN encoder has three one-dimensional convolutional blocks and maps a 1,024-point spectrum to a 64-dimensional L2-normalized embedding. Same-modality tasks use a shared-weight encoder; RX-RX concatenates separately normalized Raman and XRD embeddings; the directional cross-modal tasks jointly train two encoders in a shared embedding space. The convolutional channels are 16, 32 and 64, with kernels of 7, 5 and 3, two max-pooling layers and global average pooling (13,088 parameters per encoder). Training uses symmetric InfoNCE (temperature 0.10), Adam (learning rate $10^{-3}$, weight decay $10^{-4}$), batch size 128 and at most 10 epochs. Ten percent of training materials provide validation-loss checkpoint selection with patience 3; the seed is 42. Architecture and hyperparameters are fixed across tasks and folds. The CNNs serve as minimal learned baselines under a single untuned configuration rather than as optimized retrieval models.

Canonical materials are split 80:20 between training and testing, with a validation subset drawn from training materials. R-X and X-R share the same split. Test queries search the full galleries in Table~\ref{tab:task_inventory}. We also run five fixed material-level folds and evaluate peak matching on the exact CNN test queries for paired comparisons. Metrics are Recall@1/5/10, mean reciprocal rank (MRR) and median rank; uniform random ranking has expected Recall@$k=k/G$ and MRR $H_G/G$ for gallery size $G$.

\subsection{Results}
\label{sec:retrieval_results}

\paragraph{Peak matching retrieves most materials within the Top-10.}
Across all eligible queries, Recall@1 is 60.12\% for Raman, 63.67\% for XRD and 66.53\% for Raman+XRD fusion; Recall@10 reaches 81.91\%, 83.98\% and 89.96\%, respectively (Table~\ref{tab:retrieval}). The median correct-material rank is 1 in all three tasks.

\begin{table}[t]
\centering
\caption{Full-gallery retrieval. Recall values are percentages. Peak rows use all eligible queries; CNN rows use held-out queries. Figure~\ref{fig:retrieval_results}a--c compares the methods on matched held-out queries.}
\label{tab:retrieval}
\small
\setlength{\tabcolsep}{4pt}
\begin{tabular}{llrrrrrr}
\toprule
Task & Method & $N$ & R@1 & R@5 & R@10 & MRR & Median rank\\
\midrule
R-R & Peak matching & 2,698 & 60.12 & 76.28 & 81.91 & 0.675 & 1\\
R-R & CNN & 539 & 3.71 & 9.28 & 14.84 & 0.076 & 151\\
X-X & Peak matching & 256 & 63.67 & 80.08 & 83.98 & 0.708 & 1\\
X-X & CNN & 52 & 3.85 & 7.69 & 11.54 & 0.066 & 372\\
R-X & Cross-modal CNN & 426 & 0.00 & 0.00 & 0.00 & 0.002 & 1,242.5\\
X-R & Cross-modal CNN & 426 & 0.00 & 0.23 & 0.47 & 0.003 & 1,412\\
RX-RX & Peak fusion & 239 & 66.53 & 84.52 & 89.96 & 0.750 & 1\\
RX-RX & Fusion CNN & 48 & 2.08 & 16.67 & 22.92 & 0.091 & 144.5\\
\bottomrule
\end{tabular}
\end{table}

\begin{figure}[tb]
\centering
\includegraphics[width=\textwidth]{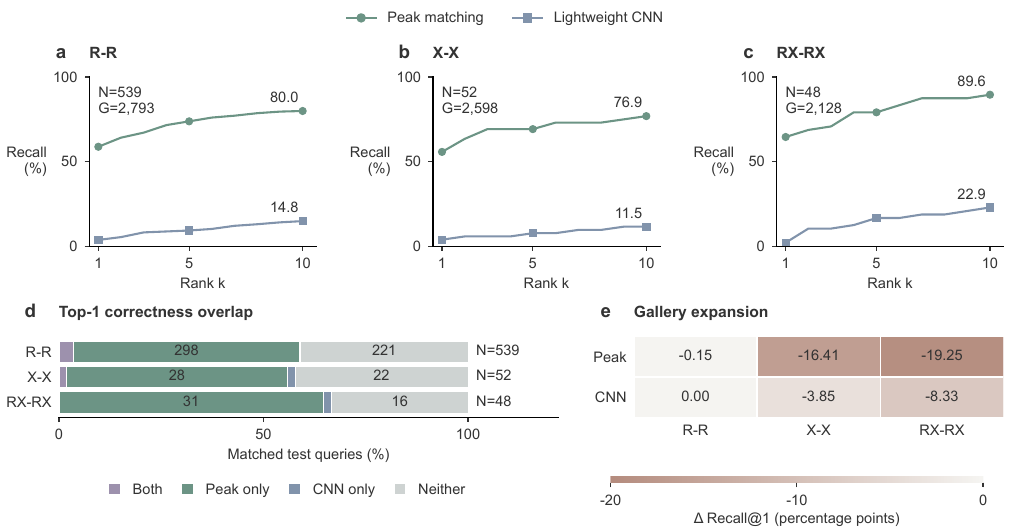}
\caption{\textbf{Retrieval performance on matched held-out queries.}
\textbf{a--c,} Recall@k for peak matching and lightweight CNNs: R-R $N=539$, X-X $N=52$ and RX-RX $N=48$; galleries contain 2,793, 2,598 and 2,128 materials.
\textbf{d,} Top-1 correctness overlap between methods.
\textbf{e,} Recall@1 change after gallery expansion, using each method's unchanged query set. Paired rank comparisons, CNN success by peak-matching rank and five-fold results are given in Supplementary Fig.~\ref*{SI-fig:retrieval_diagnostics}.}
\label{fig:retrieval_results}
\end{figure}

\paragraph{Full galleries increase XRD and fusion difficulty.}
Expanding beyond query-eligible materials adds 95 Raman, 2,342 XRD and 1,889 paired distractors. Peak-matching Recall@1 changes by $-0.15$, $-16.41$ and $-19.25$ percentage points, respectively (Figure~\ref{fig:retrieval_results}e). Materials with insufficient repeated measurements for queries therefore contribute substantially to the reference search space.

\paragraph{The lightweight CNNs recover few additional correct queries.}
On matched test queries, peak matching gives 317/539, 29/52 and 31/48 Top-1 successes for R-R, X-X and RX-RX, compared with 20/539, 2/52 and 1/48 for CNNs (Figure~\ref{fig:retrieval_results}a--d; Supplementary Fig.~\ref*{SI-fig:retrieval_diagnostics}). Nineteen of the 20 Raman CNN successes are also solved by peak matching. One CNN-only Top-1 case occurs in each task: Strontium Nitrate, Spinel and Claringbullite, which peak matching ranks at 273, 944 and 4. These cases show limited query-level complementarity. Five-fold results retain the overall pattern (Supplementary Fig.~\ref*{SI-fig:retrieval_diagnostics}).

\paragraph{Cross-modal retrieval remains near random.}
The R-X encoder returns no correct material in the Top-10 among 426 test queries. X-R returns one at Top-5 and two at Top-10 (Table~\ref{tab:retrieval}). The corresponding random expectations are 1.64 and 1.53 Top-10 hits. Training diagnostics also fail to establish positive-pair similarity above random negatives. In contrast, RX-RX fusion compares spectra within each modality before combining scores; its higher retrieval accuracy does not require a shared Raman--XRD embedding.

\section{Open-Ended Foundation-Model Identification}
\label{sec:foundation}

\subsection{Evaluation protocol}

We select 40 distinct material IDs from the R-R and X-X peak-matching results: 20 Raman and 20 XRD (Figure~\ref{fig:overview}b--c). Within each modality, 10 queries have rank 1 and 10 have ranks 2--5, selected deterministically with seed 42. The pilot therefore tests open-ended identification on cases recoverable within the conventional method's Top-5.

Claude Opus 4.5, Gemini 2.5 Pro and GPT-5.2 receive the same samples under seven conditions: raw image/direct, raw image/evidence-based reasoning, processed image/direct, processed image/reasoning, peak list/direct, self-extraction/direct and self-extraction/reasoning. The prompts request a JSON material name and confidence; reasoning conditions additionally request concise evidence and candidate assessment. Models receive no candidate list and cannot use external tools or reference-library lookup. The experiment yields 840 responses. Raw-image axes are labeled \textit{x} and \textit{intensity}; processed images label Raman shift in cm$^{-1}$ or XRD $2\theta$ in degrees. Prompts did not specify the X-ray wavelength, so d-spacings could not be derived directly from $2\theta$. Exact prompts, returned model IDs, API settings and response-repair records are provided in SI.

The original scorer maps normalized answers through a release-derived alias table and gives 0/840 exact-ID matches. That rule excludes ambiguous aliases, including Quartz and Rutile, and misses valid name variants. We therefore adjudicate 759 unique ground-truth/prediction pairs and join decisions back to request IDs. Correct labels require the same material or a phase-compatible scientific equivalent. Composition, different-polymorph and family matches receive partial credit; incorrect identities and abstentions are incorrect. Deterministic truncation of auxiliary lists to schema length limits resolves 127 schema failures without editing material predictions; one truncated Gemini response is completed by a logged retry. The original outputs, strict scores and pair-level decisions remain in the audit. Identity adjudication was conducted by researchers with relevant domain expertise, with assistance from Codex. The reviewers were aware of the model identities during adjudication. Further details of the adjudication procedure are provided in the SI.

\subsection{Results}
\label{sec:foundation_results}

\begin{figure}[tb]
\centering
\includegraphics[width=\textwidth]{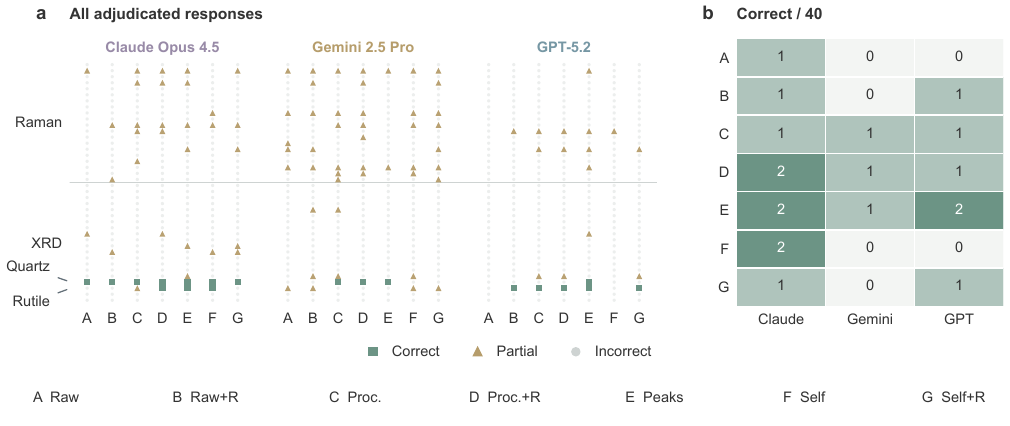}
\caption{\textbf{Foundation-model identification.}
\textbf{a,} All 840 adjudicated responses; rows are the same 40 samples in every model block, with Raman above XRD. Squares, triangles and circles denote correct, partial and incorrect identities; labeled rows mark the two materials with correct identifications.
\textbf{b,} Correct counts by model and condition, $N=40$ per cell. Conditions A--G denote Raw, Raw+R, Proc., Proc.+R, Peaks, Self and Self+R, respectively. Raw, Proc., Peaks and Self denote raw image, processed image, supplied peak list and self-extraction; +R denotes reasoning.}
\label{fig:foundation_results}
\end{figure}

\paragraph{Correct identities concentrate on two XRD materials.}
Identity adjudication confirms 19/840 responses (2.26\%); 91 (10.83\%) are partial matches and 730 (86.90\%) are incorrect (Figure~\ref{fig:foundation_results}a; Table~\ref{tab:fm_model}). All confirmed responses identify Quartz/$\alpha$-quartz (11) or Rutile/\ce{TiO2} (8) from XRD input. Raman yields 0/420 correct responses and 69 partial matches, compared with 19/420 and 22 for XRD. Thus, the observed modality difference is concentrated in two material identities.

\paragraph{Representation and reasoning changes yield small absolute gains.}
Correct counts across the seven conditions are 1, 2, 3, 4, 5, 2 and 2 out of 120 responses each (Figure~\ref{fig:foundation_results}b). Because all conditions share the same 40 materials, differences of one to four correct responses do not establish a reliable condition effect. Peak-list input gives the largest count, at 4.17\%. In paired direct/reasoning comparisons, reasoning rescues one response for raw images and one for processed images; self-extraction rescues one and loses one. Most responses remain incorrect across representations and prompt formats.

\paragraph{Model outputs differ in specificity and cost.}
Claude produces 10 correct identities, Gemini three and GPT-5.2 six (Table~\ref{tab:fm_model}). Gemini gives the most partial matches. Representative partial answers include anatase for rutile, which preserves composition but changes polymorph, and vanadinite for wakefieldite-(Ce), which preserves only the vanadate family. Sulfate, carbonate and zeolite relationships account for 61 of the 91 partial matches (36, 16 and 9, respectively).

Recorded API usage totals \$11.78 for the 840-response campaign. Mean response times are 15.7 s for Claude, 14.9 s for Gemini and 3.6 s for GPT-5.2 (Table~\ref{tab:fm_model}; Supplementary Fig.~\ref*{SI-fig:usage}). These measurements describe the recorded model versions and execution settings.

\begin{table}[t]
\centering
\caption{Identity-adjudicated foundation-model results, $N=280$ responses per model. Cost is the recorded usage-based campaign estimate; latency is the mean recorded response time.}
\label{tab:fm_model}
\small
\setlength{\tabcolsep}{5pt}
\begin{tabular}{lrrrrr}
\toprule
Model & Correct & Partial & Incorrect & Cost (USD) & Latency (s)\\
\midrule
Claude Opus 4.5 & 10 (3.57\%) & 30 & 240 & 7.83 & 15.7\\
Gemini 2.5 Pro & 3 (1.07\%) & 46 & 231 & 2.68 & 14.9\\
GPT-5.2 & 6 (2.14\%) & 15 & 259 & 1.27 & 3.6\\
\midrule
Total & 19 (2.26\%) & 91 & 730 & 11.78 & --\\
\bottomrule
\end{tabular}
\end{table}

\FloatBarrier
\section{Discussion}

SpectraNet separates three parts of material identification: the experimental record, retrieval against a measured reference space and prediction from a foundation model's existing knowledge. Reference-gallery construction materially changes XRD and fusion retrieval accuracy. A benchmark that retains single-measurement materials as gallery candidates therefore captures a broader search problem than one restricted to repeated-measurement query materials.

Peak matching is an effective reference method in this setting. The lightweight CNNs contribute three additional Top-1 successes on matched queries, while the cross-modal encoder remains near random. These learned results describe a fixed small architecture trained on heterogeneous experimental records with material-disjoint testing. Larger training sets, spectral-domain transfer and ranking objectives are natural extensions.

Open-ended identification remains difficult even when models receive supplied peak lists: only 5/120 such responses identify the correct material. These end-to-end outcomes combine spectral interpretation and material matching. A useful next experiment would give foundation models candidates retrieved by conventional matching and test whether reference evidence improves reranking. RRUFF spectra and associated peak data are publicly available and may be present in model pretraining corpora. The two correctly identified minerals, quartz and rutile, are among the most widely documented reference phases, so these successes may reflect recalled reference patterns rather than spectral interpretation.

The 840 foundation-model responses share 40 materials across conditions, with successes restricted to two minerals. The XRD and fusion CNN test sets contain 52 and 48 queries. These sample sizes limit model, modality and small-effect comparisons. Cross-modal pairs link material identities across records, while future specimen-matched measurements could support a more tightly controlled alignment task.

\section{Conclusions}

SpectraNet combines \releaseN{} experimental spectra with a curated Raman/XRD material-identification benchmark. Full reference galleries expose retrieval difficulty that query-restricted galleries miss. Peak matching achieves 60--67\% Recall@1 and 82--90\% Recall@10, whereas the tested CNNs generalize weakly to unseen materials. Three foundation models identify 19 of 840 open-ended responses correctly. The resource, frozen task definitions and query-level outputs support further work on spectral retrieval, multimodal alignment and reference-assisted material identification.

\section*{Acknowledgement}
This work (Y.L., discussion) is partially supported by the Center for Nanophase Materials Sciences (CNMS), which is a US Department of Energy, Office of Science User Facility at Oak Ridge National Laboratory.

\section*{Data availability}
SpectraNet is hosted at \url{https://huggingface.co/datasets/kookil/spectranet}. The code repository is \url{https://github.com/the-wang-lab-code/SpectraNet_internal}. Release checksums, curated identity mappings and frozen query/gallery manifests identify the data and task definitions used in this study. The manuscript-associated evaluation records contain query-level rankings, prompt templates, model responses and identity-adjudication decisions.

\FloatBarrier
\bibliographystyle{rsc}
\setlength{\bibsep}{3pt}
{\small\bibliography{ref}}
\end{document}


\begin{center}
{\Large\bfseries Supplementary Information}\\[1em]
{\large\bfseries SpectraNet: An Experimental Multimodal Spectroscopy Benchmark for Material Identification}\\[1.2em]
{\normalsize
Yijun Gu$^{a,\dagger}$, Jingyun Yang$^{b,\dagger}$, Yongtao Liu$^{c}$, Haozhe Wang$^{b,*}$\\[0.5em]
$^{a}$University of North Carolina at Chapel Hill, Chapel Hill, NC 27599, USA\\
$^{b}$Duke University, Durham, NC 27708, USA\\
$^{c}$Oak Ridge National Laboratory, Oak Ridge, TN 37830, USA\\
$^{\dagger}$These authors contributed equally to this work.\\
$^{*}$Corresponding author: haozhe.wang@duke.edu}
\end{center}

\vspace{1em}

\section{Release Coverage and Metadata}

\begin{table}[htb]
\centering
\caption{Source--modality spectrum counts in the frozen release. Zeros denote absent modalities.}
\label{tab:source_modality}
\begin{tabular}{lrrrrr}
\toprule
Source & Raman & XRD & MS & FTIR & Total\\
\midrule
RRUFF & 18,680 & 2,973 & 0 & 48 & 21,701\\
ROD & 1,078 & 0 & 0 & 0 & 1,078\\
MoNA & 0 & 0 & 218,415 & 0 & 218,415\\
\midrule
Spectra & 19,758 & 2,973 & 218,415 & 48 & 241,194\\
Materials & 3,156 & 2,680 & 46,417 & 48 & 50,046\\
\bottomrule
\end{tabular}

\smallskip\small Material counts overlap across modalities; the final column is the union.
\end{table}

\section{Material-Identity Curation and Benchmark Integrity}

\subsection{Exact-spectrum identity conflicts}

The main text describes the rationale for applying a benchmark-specific material-identity layer without rewriting the frozen SpectraNet release. Here we report the detailed audit accounting. The audit covers 22,731 Raman/XRD assets and searches for numerically identical spectra assigned to different material identities. Such assignments would create ambiguous retrieval targets because identical numerical evidence could support more than one label.

The audit identifies 770 cross-material exact-spectrum groups involving 1,542 assets and 683 pre-existing material identifiers. Among them, 643 groups share the same normalized material name and are treated as canonical-mapping or duplicate-identity inconsistencies. These groups form 255 connected components and imply remapping of 321 benchmark material identifiers. The remaining 127 groups contain different or missing normalized material names and are excluded rather than automatically merged. The frozen release remains unchanged.

\begin{table}[H]
\centering
\caption{Detailed accounting of the benchmark-specific exact-spectrum identity audit.}
\label{tab:identity_audit}
\small
\begin{tabular}{lr}
\toprule
Audit quantity & Count \\
\midrule
Raman/XRD assets audited & 22,731 \\
Cross-material exact-spectrum groups & 770 \\
Assets in cross-material groups & 1,542 \\
Pre-existing material IDs touched & 683 \\
Same-name exact-spectrum groups & 643 \\
Connected components from same-name groups & 255 \\
Material IDs remapped & 321 \\
Different/missing-name ambiguous groups excluded & 127 \\
Remaining cross-material exact-spectrum ambiguities & 0 \\
\bottomrule
\end{tabular}
\end{table}

\subsection{Gallery-only material statistics}

The main benchmark table reports the final query and gallery sizes. The additional statistics below quantify the materials admitted to the reference gallery specifically because gallery eligibility is less restrictive than query eligibility. These materials are valid reference-library candidates even when they lack enough independent measurements to form a leakage-controlled query/positive pair.

\begin{table}[H]
\centering
\caption{Gallery-only materials introduced by the full reference-gallery definition. ``Single target asset'' counts gallery-only materials represented by exactly one strict asset in the target reference modality.}
\label{tab:gallery_only}
\small
\begin{tabular}{lrrr}
\toprule
Task & Gallery-only & Single target asset & Additional note \\
\midrule
R-R & 95 & 95 & Raman \\
X-X & 2,342 & 2,342 & XRD \\
R-X & 470 & 453 & XRD \\
X-R & 665 & 79 & Raman \\
RX-RX & 1,889 & 1,889 & XRD; 16 also single Raman \\
\bottomrule
\end{tabular}
\end{table}

\subsection{Leakage and integrity checks}

Every frozen query has exactly one positive canonical material in its task-specific full gallery. No gallery contains duplicate canonical materials. The R-R, X-X, and RX-RX query/positive relations are numerically independent. No broken assets or unresolved cross-material exact-spectrum ambiguities are admitted.

The R-R, X-X, and RX-RX query files are byte-identical to the corresponding frozen strict-benchmark sources. The R-X and X-R query materials and asset identifiers are identical to the frozen shared Raman/XRD manifest. Thus, gallery expansion changes only the candidate space, not the test questions.

\begin{table}[H]
\centering
\caption{Benchmark-construction integrity checks.}
\label{tab:benchmark_integrity}
\small
\begin{tabularx}{\textwidth}{Yl}
\toprule
Check & Result \\
\midrule
Exactly one positive canonical material per query & PASS \\
Duplicate canonical materials within galleries & 0 \\
Cross-material exact-spectrum ambiguity after curation & 0 \\
Broken source assets admitted & 0 \\
Same-modality / paired query-positive numerical independence & PASS \\
R-R, X-X, RX-RX query manifests changed & No \\
R-X / X-R shared query identities changed & No \\
Reconstruction checksum failures (19 controlled files) & 0 \\
\bottomrule
\end{tabularx}
\end{table}

\section{Retrieval Implementation and Evaluation Details}

\subsection{Peak matching and multimodal fusion}

R-R and X-X use deterministic modality-specific peak matching to rank the full target-modality gallery. For RX-RX, Raman and XRD similarities are computed independently and combined using the fixed equal-weight rule
\begin{equation}
S_{\mathrm{RX}} = 0.5 S_{\mathrm{Raman}} + 0.5 S_{\mathrm{XRD}}.
\end{equation}
Here $S_{\mathrm{Raman}}$ and $S_{\mathrm{XRD}}$ denote per-query z-scored gallery similarities (population standard deviation, denominator floor $10^{-12}$). The fusion weight is not tuned on the test queries. Direct cross-modal peak-position matching is not used for R-X or X-R because Raman shift and XRD $2\theta$ are different physical coordinate systems.

\subsection{CNN protocol and material-disjoint splits}

The CNNs use fixed lightweight encoders. R-R and X-X use one-dimensional convolutional encoders, RX-RX uses the corresponding dual-modality representation, and R-X / X-R use two modality-specific encoders projected into a shared embedding space. The architecture, spectral preprocessing, embedding definition, loss, optimizer, early-stopping logic, and random seed are unchanged between restricted- and full-gallery evaluation. The same configuration is used across tasks and folds.

Each modality encoder has 13,088 parameters. The executable configuration is summarized below.

\begin{table}[H]
\centering
\caption{Primary material-disjoint CNN evaluation partitions. The two directional cross-modal tasks use the same shared split.}
\label{tab:cnn_splits}
\begin{tabular}{lrrr}
\toprule
Task & Eligible materials & Train materials & Test queries \\
\midrule
R-R & 2,698 & 2,159 & 539 \\
X-X & 256 & 204 & 52 \\
R-X / X-R & 2,128 & 1,702 & 426 \\
RX-RX & 239 & 191 & 48 \\
\bottomrule
\end{tabular}
\end{table}

\begin{table}[H]
\centering
\caption{Executable retrieval configuration, shared across tasks and folds. Distances and Gaussian widths are in resampled grid points.}
\label{tab:cnn_configuration}
\small
\begin{tabularx}{\textwidth}{lY}
\toprule
Component & Configuration\\
\midrule
Input grid & 1,024 points; Raman 200--1,200 cm$^{-1}$; XRD 5--90$^\circ$ $2\theta$\\
Preprocessing & Linear interpolation; subtract in-range first percentile; divide by in-range 99th percentile; clip to $[0,5]$\\
Peak representation & Intensity-weighted impulses; prominence/distance: Raman 0.05/15, XRD 0.02/3; Gaussian $\sigma=2$; L2 normalization\\
Encoder & \shortstack[l]{Conv1D(1,16,7)--ReLU--MaxPool(2)\\Conv1D(16,32,5)--ReLU--MaxPool(2)\\Conv1D(32,64,3)--ReLU--global average pooling}\\
Embedding & Linear(64,64), L2 normalization; 13,088 parameters per encoder\\
Loss & Symmetric InfoNCE; temperature 0.10\\
Optimizer & Adam; learning rate $10^{-3}$; weight decay $10^{-4}$\\
Training & Batch size 128; maximum 10 epochs; early-stopping patience 3\\
Validation & 10\% of training materials; validation-loss checkpoint selection\\
Split and seed & Material-level 80:20; five fixed material folds; seed 42\\
Fusion & Peak scores averaged 0.5/0.5; CNN modality embeddings concatenated and L2-normalized\\
Cross-modal model & Joint Raman/XRD encoders and one shared embedding space; shared split in both directions\\
\bottomrule
\end{tabularx}
\end{table}

\subsection{Metrics and random-ranking expectations}

For query $q$ with ground-truth rank $r_q$, Recall@$K$ is the fraction of queries satisfying $r_q\leq K$. Mean reciprocal rank is
\begin{equation}
\mathrm{MRR}=\frac{1}{N}\sum_{q=1}^{N}\frac{1}{r_q}.
\end{equation}
Median rank is reported as an additional distributional summary. For a gallery of $G$ materials containing one positive material, uniformly random ranking has expected Recall@$K=K/G$ and expected MRR $H_G/G$, where $H_G$ is the $G$th harmonic number.

\begin{table}[H]
\centering
\caption{Random-ranking expectations for the full reference-gallery sizes. Recall values are percentages.}
\label{tab:random_baselines}
\small
\begin{tabular}{rrrrrr}
\toprule
Gallery & R@1 & R@5 & R@10 & Expected MRR & Median rank \\
\midrule
2,793 & 0.04 & 0.18 & 0.36 & 0.003 & 1,397 \\
2,598 & 0.04 & 0.19 & 0.38 & 0.003 & 1,299.5 \\
2,128 & 0.05 & 0.23 & 0.47 & 0.004 & 1,064.5 \\
\bottomrule
\end{tabular}
\end{table}

\section{Reference-Gallery Sensitivity}

The earlier sensitivity run reused query-eligible materials as the candidate gallery. It is retained only to quantify the consequence of that restriction. Query manifests, preprocessing, model settings, material splits, and random seed are unchanged between the restricted- and full-gallery evaluations.

\begin{table}[H]
\centering
\caption{Change in retrieval performance after replacing query-restricted galleries with the full modality-specific reference galleries. Values are absolute percentage-point changes.}
\label{tab:gallery_sensitivity}
\small
\begin{tabular}{lrr}
\toprule
Task / method & $\Delta$R@1 & $\Delta$R@10 \\
\midrule
R-R Peak matching & $-0.15$ & $-0.26$ \\
R-R CNN & $0.00$ & $-0.93$ \\
X-X Peak matching & $-16.41$ & $-6.64$ \\
X-X CNN & $-3.85$ & $-21.15$ \\
R-X Cross-modal CNN & $0.00$ & $0.00$ \\
X-R Cross-modal CNN & $0.00$ & $0.00$ \\
RX-RX Peak fusion & $-19.25$ & $-9.62$ \\
RX-RX Fusion CNN & $-8.33$ & $-10.42$ \\
\bottomrule
\end{tabular}
\end{table}

\begin{table}[H]
\centering
\caption{Restricted- versus full-gallery deterministic retrieval results. Recall values are percentages.}
\label{tab:deterministic_restricted_full}
\small
\setlength{\tabcolsep}{5pt}
\begin{tabular}{lrrrrrr}
\toprule
Task / gallery & Gallery & R@1 & R@5 & R@10 & MRR & Median rank \\
\midrule
R-R restricted & 2,698 & 60.27 & 76.43 & 82.17 & 0.677 & 1 \\
R-R full & 2,793 & 60.12 & 76.28 & 81.91 & 0.675 & 1 \\
X-X restricted & 256 & 80.08 & 89.06 & 90.63 & 0.840 & 1 \\
X-X full & 2,598 & 63.67 & 80.08 & 83.98 & 0.708 & 1 \\
RX-RX restricted & 239 & 85.77 & 97.91 & 99.58 & 0.909 & 1 \\
RX-RX full & 2,128 & 66.53 & 84.52 & 89.96 & 0.750 & 1 \\
\bottomrule
\end{tabular}
\end{table}

The Raman result is essentially unchanged because only 95 candidate materials are added. XRD and paired Raman+XRD are affected much more strongly because the candidate pools expand by approximately an order of magnitude. These restricted-gallery values are therefore treated only as a benchmark-design sensitivity analysis, not as primary performance estimates.

\section{CNN Robustness and Learning Diagnostics}

\subsection{Five-fold material-level verification}

The fixed five-fold analysis repeats the material-disjoint evaluation without fold-specific tuning. Recall values are expressed as percentages.

\begin{table}[H]
\centering
\caption{Fixed five-fold material-level verification under full-gallery evaluation. Values are mean $\pm$ standard deviation.}
\label{tab:fivefold_cnn}
\small
\setlength{\tabcolsep}{5pt}
\begin{tabular}{lrrrr}
\toprule
Task & R@1 & R@5 & R@10 & MRR \\
\midrule
R-R & $1.33\pm0.60$ & $3.67\pm1.56$ & $6.52\pm2.91$ & $0.033\pm0.013$ \\
X-X & $4.21\pm2.27$ & $7.91\pm6.21$ & $11.05\pm7.29$ & $0.067\pm0.034$ \\
R-X & $0.00\pm0.00$ & $0.14\pm0.21$ & $0.47\pm0.37$ & $0.003\pm0.001$ \\
X-R & $0.05\pm0.11$ & $0.28\pm0.20$ & $0.47\pm0.17$ & $0.003\pm0.001$ \\
RX-RX & $4.96\pm3.33$ & $10.22\pm5.92$ & $15.79\pm8.69$ & $0.083\pm0.043$ \\
\bottomrule
\end{tabular}
\end{table}

\subsection{Cross-modal learning diagnostic}

The main R-X / X-R encoder and cross-validation fold~1 fail the diagnostic criterion that matched Raman--XRD material pairs should have greater similarity than random negative pairs. This is consistent with the near-random directional retrieval results. Material splits, finite outputs, ranking dimensions and checksums pass the technical checks.

The near-random retrieval and failed positive-pair diagnostic identify a learning limitation of this lightweight dual encoder.

\section{Peak Matching--CNN Success Overlap}

\subsection{Top-1 overlap}

Peak Matching is restricted to the exact held-out query IDs used by the CNN for R-R, X-X, and RX-RX. Each shared query is classified as both correct at Rank~1, Peak-only correct, CNN-only correct, or both incorrect.

Query-level correctness overlap is shown in main-text Figure~\ref*{MAIN-fig:retrieval_results}d; paired ranks and rank-bin diagnostics appear in Supplementary Fig.~\ref{fig:retrieval_diagnostics}.

\begin{table}[H]
\centering
\caption{Top-1 correctness overlap between Peak Matching and CNN retrieval. ``Overlap'' is the fraction of CNN Top-1 successes that are also Peak-Matching Top-1 successes.}
\label{tab:peak_cnn_top1}
\scriptsize
\setlength{\tabcolsep}{3.5pt}
\begin{tabular}{lrrrrrr}
\toprule
Task & $N$ & Both & Peak only & CNN only & Both wrong & Overlap \\
\midrule
R-R & 539 & 19 & 298 & 1 & 221 & 95.0\% \\
X-X & 52 & 1 & 28 & 1 & 22 & 50.0\% \\
RX-RX & 48 & 0 & 31 & 1 & 16 & 0.0\% \\
\midrule
Total & 639 & 20 & 357 & 3 & 259 & 87.0\% \\
\bottomrule
\end{tabular}
\end{table}

For R-R, 19 of the 20 CNN Top-1 successes (95\%) are also Peak-Matching Top-1 successes. Peak-Matching ground-truth ranks are significantly better among CNN-correct than CNN-incorrect Raman queries (one-sided Mann--Whitney test, $p=0.00115$). Raman CNN successes concentrate among queries also solved by peak matching.

``Comparatively easy'' refers to retrieval-instance difficulty, not chemical simplicity. A favorable Peak-Matching rank can arise from spectrum quality, peak distinctiveness, query/reference similarity, or gallery composition and therefore does not establish that the material itself is chemically simple.

\subsection{Top-5 and Top-10 overlap}

Raman overlap remains high at Top-5 and Top-10; the XRD and fusion counts are sparse.

\begin{table}[H]
\centering
\caption{Fraction of CNN successes that are also Peak-Matching successes at the same retrieval cutoff.}
\label{tab:peak_cnn_topk}
\begin{tabular}{lrr}
\toprule
Task & Top-5 overlap & Top-10 overlap \\
\midrule
R-R & 92.00\% & 93.75\% \\
X-X & 75.00\% & 66.67\% \\
RX-RX & 75.00\% & 81.82\% \\
\bottomrule
\end{tabular}
\end{table}

\subsection{CNN-only Top-1 cases}

CNN successes are not a strict subset of Peak-Matching successes. One CNN-only Top-1 case occurs in each task. The Raman and XRD peak-matching ranks are 273 and 944; the paired case has peak-matching rank 4.

\begin{table}[H]
\centering
\caption{CNN-only Top-1 retrievals.}
\label{tab:cnn_only_cases}
\begin{tabular}{llrr}
\toprule
Task & Material & CNN rank & Peak rank \\
\midrule
R-R & Strontium Nitrate & 1 & 273 \\
X-X & Spinel & 1 & 944 \\
RX-RX & Claringbullite & 1 & 4 \\
\bottomrule
\end{tabular}
\end{table}

These three queries provide case-level examples of complementary rankings.

\section{Technical Quality Assurance and Reproducibility}

The final full-gallery retrieval evaluation completes with technical QA status \textbf{PASS}. The query manifests, material splits, preprocessing, seed, and training settings are unchanged relative to the frozen baseline definition. The complete rankings contain 12,748,427 query--candidate rows. Fifty-eight controlled outputs are re-hashed after the final run, with zero checksum failures. Total runtime is 647.21~s.

The cross-modal learning diagnostic is tracked separately from technical QA. Its failure indicates that the learned representation does not establish the intended positive-pair separation; it does not indicate corrupted data, invalid splits, or malformed rankings.

\begin{table}[H]
\centering
\caption{Technical quality assurance for the final full-gallery retrieval run.}
\label{tab:stage2_qa}
\small
\begin{tabularx}{\textwidth}{Yl}
\toprule
Check & Result \\
\midrule
Overall technical QA & PASS \\
Query manifests changed & No \\
Material splits changed & No \\
Preprocessing / training settings changed & No \\
Train/test material overlap & 0 \\
Duplicate canonical materials in gallery & 0 \\
Queries without exactly one positive material & 0 \\
Broken admitted assets & 0 \\
Unresolved cross-material exact-spectrum ambiguity & 0 \\
Invalid / non-finite scores or ranks & 0 \\
Full ranking rows & 12,748,427 \\
Controlled output checksum failures (58 files) & 0 \\
Total runtime & 647.21 s \\
Cross-modal learning diagnostic & FAIL (learning; not technical QA) \\
\bottomrule
\end{tabularx}
\end{table}

The reproducibility package retains task-specific query and gallery manifests, per-query metrics, Top-10 candidates, complete rankings, five-fold summaries, model/configuration artifacts, QA summaries, and checksums.

\section{Foundation-Model Protocol and Identity Adjudication}

\subsection{Sample selection and inputs}

The frozen sample manifest contains 40 distinct canonical material IDs: 20 Raman and 20 XRD. In each modality, 10 samples have deterministic peak-matching rank 1 and 10 have ranks 2--5. Selection uses seed 42 and a deterministic hash-based ordering within each stratum. All seven prompt conditions use these same samples.

Raw release images use blind axis labels (\textit{x}, \textit{intensity}); processed images show Raman shift (cm$^{-1}$) or XRD $2\theta$ (degrees), with normalized intensity (a.u.). Neither the prompt templates nor these image labels provide an X-ray wavelength. Raw and processed images are rendered at 1,200 $\times$ 800 pixels from the selected experimental arrays. Supplied peak lists are separate text inputs. Self-extraction conditions use the raw image and ask the model to derive its own spectral features. External tools, database lookup, candidate names and hidden identities are not supplied. Exact rendering parameters are listed in Table~\ref{tab:rendering_parameters}.

\subsection{Model identities and execution}

The returned identifiers are \texttt{claude-opus-4-5-20251101}, \texttt{gemini-2.5-pro} and \texttt{gpt-5.2-2025-12-11}; GPT was requested as \texttt{gpt-5.2}. Each family contributes 280 final responses, and all returned model identities were confirmed against the requested family/version.

The executed runner sets a 4,800-token output limit, rather than the 700-token limit in the initial request manifest. Claude uses enabled thinking with a 1,024-token budget; Gemini uses a 1,024-token thinking budget with thoughts excluded from the returned text; GPT uses reasoning effort \texttt{none}. Temperature is unset. One truncated Gemini response is completed with a logged 16,384-token retry. Request IDs, timestamps, actual token usage, retries and returned model IDs remain in the per-response records.

\subsection{Parsing and adjudication}

The response audit records 128 initial schema or format failures (91 Claude, 15 Gemini and 22 GPT). Of these, 127 are valid JSON responses whose auxiliary lists exceed schema limits: 91 Claude, 14 Gemini and 22 GPT. Deterministic post-processing retains the first six evidence/features or the first five considered candidates, preserving \texttt{final\_material}; the logged \texttt{repair\_changes\_json} records each path and original/retained length. One truncated Gemini response is completed by the logged retry described above. These are parsing repairs, not evidence of scientific correctness. The original strict canonical-ID scorer yields 0/840 correct. Its alias table excludes names linked to several release IDs and does not interpret phase adjectives or parenthetical chemical names.

Identity adjudication covers 759 unique ground-truth/prediction pairs, with decisions joined back to all 840 request IDs. Correct means the same material or a phase-compatible scientific equivalent, including Quartz/$\alpha$-quartz and Rutile/\ce{TiO2}. A correct formula without a resolved phase, a different polymorph, or a supported composition/family relationship is partial. Incorrect identities, generic descriptions and abstentions are incorrect. Researchers with relevant domain expertise reviewed the identity decisions item by item, with Codex assistance, using frozen names/formulas, alias/conflict tables and reference evidence. Model identities were visible. The 68 flagged response records are a retained audit subset, not the full set of 759 adjudicated pairs. The final labels are 19 correct, 91 partial and 730 incorrect.

Repeated responses of the same sample are retained as condition-level observations. They are not treated as independent material samples. Paired direct/reasoning comparisons use the same model and sample under the same representation.

\section{Full Foundation-Model Results and Recorded Usage}

\begin{table}[H]
\centering
\caption{Full model-by-condition identity outcomes. Each row contains the same 40 samples.}
\label{tab:fm_full_conditions}
\small
\begin{tabular}{llrrr}
\toprule
Model & Condition & Correct & Partial & Incorrect\\
\midrule
Claude & Raw/direct & 1 & 2 & 37\\
Claude & Raw/reasoning & 1 & 3 & 36\\
Claude & Processed/direct & 1 & 6 & 33\\
Claude & Processed/reasoning & 2 & 5 & 33\\
Claude & Peak list/direct & 2 & 6 & 32\\
Claude & Self/direct & 2 & 3 & 35\\
Claude & Self/reasoning & 1 & 5 & 34\\
\midrule
Gemini & Raw/direct & 0 & 6 & 34\\
Gemini & Raw/reasoning & 0 & 8 & 32\\
Gemini & Processed/direct & 1 & 8 & 31\\
Gemini & Processed/reasoning & 1 & 7 & 32\\
Gemini & Peak list/direct & 1 & 2 & 37\\
Gemini & Self/direct & 0 & 7 & 33\\
Gemini & Self/reasoning & 0 & 8 & 32\\
\midrule
GPT-5.2 & Raw/direct & 0 & 0 & 40\\
GPT-5.2 & Raw/reasoning & 1 & 1 & 38\\
GPT-5.2 & Processed/direct & 1 & 3 & 36\\
GPT-5.2 & Processed/reasoning & 1 & 3 & 36\\
GPT-5.2 & Peak list/direct & 2 & 5 & 33\\
GPT-5.2 & Self/direct & 0 & 1 & 39\\
GPT-5.2 & Self/reasoning & 1 & 2 & 37\\
\bottomrule
\end{tabular}
\end{table}

\begin{table}[H]
\centering
\caption{Recorded final-response cost and latency. Costs are usage-based USD estimates. Campaign spans include pacing and waits; response times describe individual terminal records.}
\label{tab:fm_cost_latency}
\small
\begin{tabular}{lrrrrrr}
\toprule
Model & Total USD & USD/response & Mean s & Median s & p90 s & Campaign min\\
\midrule
Claude & 7.8291 & 0.02796 & 15.69 & 15.05 & 21.47 & 76.11\\
Gemini & 2.6791 & 0.00957 & 14.88 & 14.37 & 16.09 & 72.33\\
GPT-5.2 & 1.2684 & 0.00453 & 3.62 & 2.57 & 6.79 & 21.90\\
\bottomrule
\end{tabular}
\end{table}

The three recorded campaign costs sum to \$11.7766. All confirmed identities involve Quartz (11) or Rutile (8), and all use XRD input. In paired direct/reasoning comparisons, raw and processed images each gain one correct response without a loss; self-extraction gains one and loses one. Partial answers preserve narrower evidence without resolving identity: anatase for rutile preserves composition but changes polymorph, while vanadinite for wakefieldite-(Ce) preserves a vanadate-family relationship.

\clearpage
\section{Supplementary Retrieval and Usage Figures}

\begin{figure}[htb]
\centering\includegraphics[width=\textwidth]{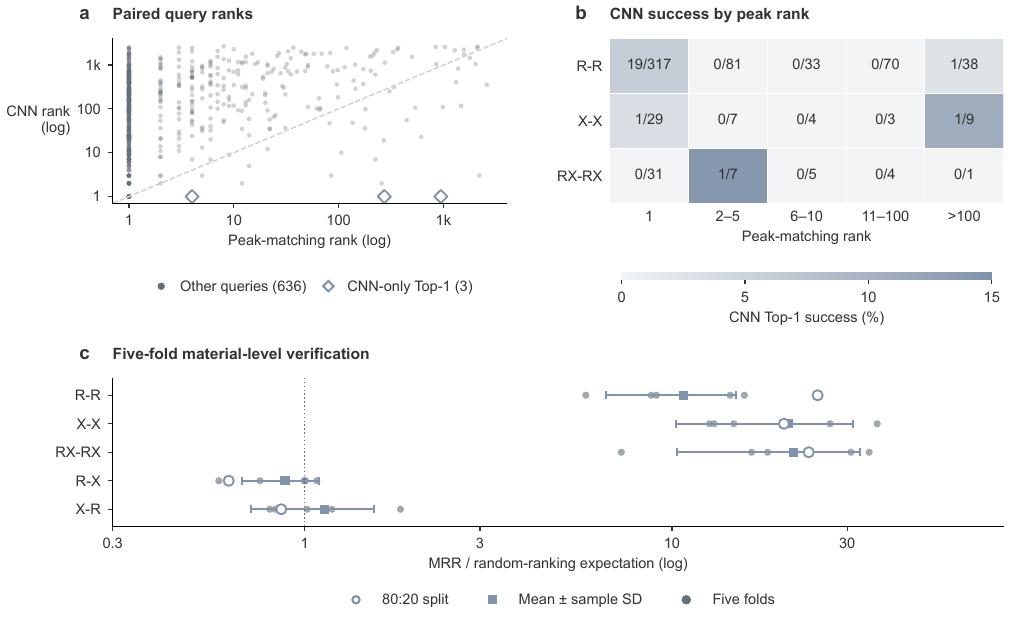}
\caption{Paired retrieval diagnostics and five-fold verification. \textbf{a,} All 639 paired query--task ranks on logarithmic axes; diamonds identify three CNN-only Top-1 successes. \textbf{b,} CNN Top-1 successes/queries by peak-matching rank bin; color denotes percentage. \textbf{c,} CNN MRR divided by random expectation $H_G/G$. Open circles show the 80:20 split; gray points show five material-level folds; squares and bars show mean $\pm$ sample SD ($n=5$ folds).}
\label{fig:retrieval_diagnostics}
\end{figure}

\begin{figure}[htb]
\centering\includegraphics[width=\textwidth]{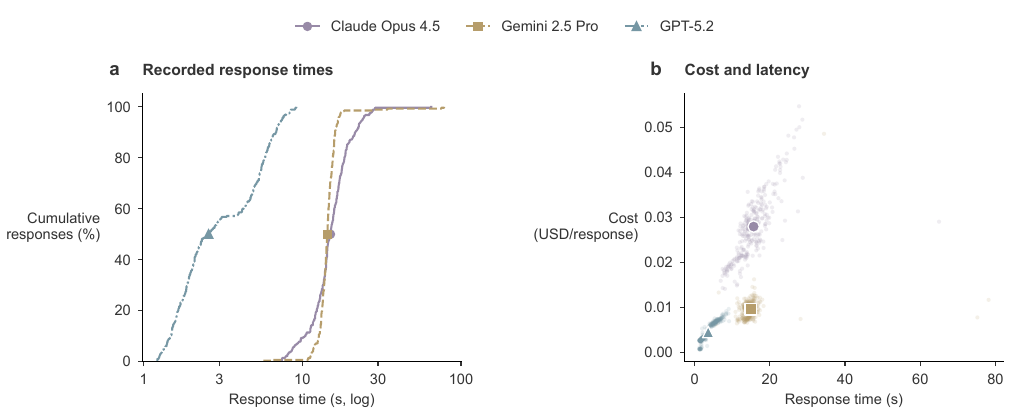}
\caption{Recorded foundation-model usage. \textbf{a,} Response-time empirical distributions, $N=280$ per model; symbols mark medians. \textbf{b,} Per-response cost and latency (faint points), with model means emphasized. Colors identify the same models in both panels; line styles and symbols provide redundant encoding. Costs are usage-based USD estimates.}
\label{fig:usage}
\end{figure}

\clearpage
\section{Exact Foundation-Model Prompt Templates}

The following files are the original frozen templates. Placeholders, JSON field names and instruction text are reproduced verbatim. They are also included as editable text files in the source package.
\lstset{basicstyle=\ttfamily\scriptsize,breaklines=true,columns=fullflexible,keepspaces=true,showstringspaces=false,frame=single,rulecolor=\color{gray},xleftmargin=3pt,xrightmargin=3pt}

\noindent\begin{minipage}{\textwidth}
\subsection{Raw/direct}
\begin{lstlisting}
You are given an experimental {MODALITY} spectrum of an unknown material.

Identify the material as specifically as the supplied spectral evidence
and your existing spectroscopy knowledge reasonably allow.

Do not use external tools, databases, web searches, or reference-library lookup.
You are not given any candidate list.
Do not assume that the correct answer belongs to any predefined set.

If a specific material identity is not defensible, give the most specific
material family you can support.

Return JSON only:

{{
  "final_material": "...",
  "confidence": "high | medium | low"
}}
\end{lstlisting}
\end{minipage}\par\medskip

\noindent\begin{minipage}{\textwidth}
\subsection{Raw/reasoning}
\begin{lstlisting}
You are given an experimental {MODALITY} spectrum of an unknown material.

Your task is to identify the material as specifically as the visible spectral
evidence and your existing spectroscopy knowledge reasonably allow.

Analyze the spectrum in a concise, evidence-based manner.

1. Spectral evidence
   Identify only the most diagnostically relevant visible features,
   such as major peak positions, relative intensities, peak widths,
   characteristic groupings, or distinctive profile features.

2. Candidate evaluation
   Consider a small number of plausible material identities or material families.
   Compare them against the observed evidence and reject alternatives that are
   inconsistent with important visible features.

3. Final identification
   Give the single most likely material identity.
   If the evidence is insufficient for a specific identity, give the most specific
   defensible material family.

Constraints:
- Do not use external tools, databases, web searches, or reference-library lookup.
- No candidate list is provided.
- You may use your existing spectroscopy and materials knowledge.
- Do not invent spectral features not visible in the supplied input.
- Prefer uncertainty over unsupported specificity.
- Keep reasoning concise.

Return JSON only:

{{
  "observed_evidence": [
    "...",
    "...",
    "..."
  ],
  "considered_candidates": [
    {{
      "name": "...",
      "assessment": "supported | possible | unlikely"
    }}
  ],
  "final_material": "...",
  "confidence": "high | medium | low"
}}
\end{lstlisting}
\end{minipage}\par\medskip

\noindent\begin{minipage}{\textwidth}
\subsection{Processed/direct}
\begin{lstlisting}
You are given an experimental {MODALITY} spectrum of an unknown material.

Identify the material as specifically as the supplied spectral evidence
and your existing spectroscopy knowledge reasonably allow.

Do not use external tools, databases, web searches, or reference-library lookup.
You are not given any candidate list.
Do not assume that the correct answer belongs to any predefined set.

If a specific material identity is not defensible, give the most specific
material family you can support.

Return JSON only:

{{
  "final_material": "...",
  "confidence": "high | medium | low"
}}
\end{lstlisting}
\end{minipage}\par\medskip

\noindent\begin{minipage}{\textwidth}
\subsection{Processed/reasoning}
\begin{lstlisting}
You are given an experimental {MODALITY} spectrum of an unknown material.

Your task is to identify the material as specifically as the visible spectral
evidence and your existing spectroscopy knowledge reasonably allow.

Analyze the spectrum in a concise, evidence-based manner.

1. Spectral evidence
   Identify only the most diagnostically relevant visible features,
   such as major peak positions, relative intensities, peak widths,
   characteristic groupings, or distinctive profile features.

2. Candidate evaluation
   Consider a small number of plausible material identities or material families.
   Compare them against the observed evidence and reject alternatives that are
   inconsistent with important visible features.

3. Final identification
   Give the single most likely material identity.
   If the evidence is insufficient for a specific identity, give the most specific
   defensible material family.

Constraints:
- Do not use external tools, databases, web searches, or reference-library lookup.
- No candidate list is provided.
- You may use your existing spectroscopy and materials knowledge.
- Do not invent spectral features not visible in the supplied input.
- Prefer uncertainty over unsupported specificity.
- Keep reasoning concise.

Return JSON only:

{{
  "observed_evidence": [
    "...",
    "...",
    "..."
  ],
  "considered_candidates": [
    {{
      "name": "...",
      "assessment": "supported | possible | unlikely"
    }}
  ],
  "final_material": "...",
  "confidence": "high | medium | low"
}}
\end{lstlisting}
\end{minipage}\par\medskip

\noindent\begin{minipage}{\textwidth}
\subsection{Peak list/direct}
\begin{lstlisting}
You are given a structured peak list extracted from an experimental
{MODALITY} spectrum of an unknown material.

Identify the material as specifically as the supplied peak information
and your existing spectroscopy knowledge reasonably allow.

Do not use external tools, databases, web searches, or reference-library lookup.
No candidate materials are provided.

Return JSON only:

{{
  "final_material": "...",
  "confidence": "high | medium | low"
}}
\end{lstlisting}
\end{minipage}\par\medskip

\noindent\begin{minipage}{\textwidth}
\subsection{Self/direct}
\begin{lstlisting}
You are given the original experimental {MODALITY} spectrum.

Before identifying the material, independently inspect the spectrum and derive
the spectral features you consider relevant for identification.

Do not use externally supplied peak annotations, candidate identities,
external tools, databases, web searches, or reference-library lookup.

Return JSON only:

{{
  "final_material": "...",
  "confidence": "high | medium | low"
}}
\end{lstlisting}
\end{minipage}\par\medskip

\noindent\begin{minipage}{\textwidth}
\subsection{Self/reasoning}
\begin{lstlisting}
You are given the original experimental {MODALITY} spectrum.

First independently extract the diagnostically relevant spectral features.
Then evaluate plausible material identities using only the supplied spectrum
and your existing scientific knowledge.

Use this sequence:

1. Self-derived spectral features
2. Candidate evaluation
3. Final material identification

Do not use external tools, databases, web searches, reference-library lookup,
externally supplied peaks, or candidate identities.

Return JSON only:

{{
  "self_derived_features": [
    "...",
    "...",
    "..."
  ],
  "considered_candidates": [
    {{
      "name": "...",
      "assessment": "supported | possible | unlikely"
    }}
  ],
  "final_material": "...",
  "confidence": "high | medium | low"
}}
\end{lstlisting}
\end{minipage}\par\medskip

\clearpage
\section{Image Rendering Parameters}

These are the executed Raman/XRD input-rendering settings, not the settings of the manuscript figures. They are recorded in \texttt{release.py} and \texttt{foundation\_inputs.py}. The same input files are used across model providers; no resolution or aspect-ratio ablation was performed.

\begin{table}[H]
\centering
\caption{Fixed spectrum-image rendering parameters. Both representations are PNG images with a 3:2 aspect ratio.}
\label{tab:rendering_parameters}
\small
\setlength{\tabcolsep}{4pt}
\begin{tabularx}{\textwidth}{p{25mm}YY}
\toprule
Parameter & Raw release image & Processed image\\
\midrule
Canvas / dpi & $6\times4$ inches at 200 dpi & $12\times8$ inches at 100 dpi\\
Image size & $1,200\times800$ pixels & $1,200\times800$ pixels\\
$x$-axis range & Native experimental coordinate; autoscaled & Raman: 200--1,200 cm$^{-1}$; XRD: 5--90$^\circ$ $2\theta$\\
Sampling & Native sampled points & 1,024 linearly interpolated points\\
Intensity & Native, linear & Linear; subtract the in-range first percentile, divide by the resulting in-range 99th percentile, clip to $[0,5]$\\
$y$-axis limits & Autoscaled for Raman/XRD & Lower limit 0; upper limit autoscaled\\
Axis labels & \textit{x}; \textit{intensity} & Raman shift (cm$^{-1}$) or $2\theta$ (degrees); normalized intensity (a.u.)\\
Line width & 1.2 pt & 1.25 pt; black (\texttt{\#111111})\\
Major ticks & \texttt{MaxNLocator(nbins=6)} on both axes & Matplotlib automatic major ticks\\
Grid / title & No grid; no title & No grid; no title\\
Export & \texttt{tight\_layout}; no tight bounding-box crop & \texttt{tight\_layout}; no tight bounding-box crop\\
\bottomrule
\end{tabularx}
\end{table}

No X-ray wavelength is supplied in either the images or prompt templates. Self-extraction uses the raw image; numerical peak-list input is supplied as text rather than as an image.